\documentclass[sigconf,10pt,nonacm]{acmart}
\graphicspath{{Figures/}}
\usepackage{subcaption}
\usepackage{multirow}
\usepackage{makecell}

\newcommand{\systemname}{LoopTransX}
\newcommand{\methodbatchdrafting}{Multi-Token Lookahead}
\newcommand{\methoddelayedverification}{Loop-Aligned Computation}
\newcommand{\methodorchestrator}{Two-Axis Orchestrator}

\newcommand{\method}[1]{%
  \ifcase#1\relax
  \or\methodbatchdrafting
  \or\methoddelayedverification
  \or\methodorchestrator
  \fi}
\AtBeginDocument{%
  }

\setcopyright{none}
\renewcommand\footnotetextcopyrightpermission[1]{}

\begin{document}

\title{\systemname{}: Lossless Acceleration of Looped Transformer Decoding on Mobile NPUs}

\author{Taehwan Park}
\authornote{Equal contribution.}
\affiliation{%
  \institution{UNIST}
  \city{Ulsan}
  \country{Republic of Korea}
}
\email{pth2002@unist.ac.kr}

\author{Joonha Park}
\authornotemark[1]
\affiliation{%
  \institution{UNIST}
  \city{Ulsan}
  \country{Republic of Korea}
}
\email{joonhapark@unist.ac.kr}

\author{Jaeyun Shim}
\affiliation{%
  \institution{UNIST}
  \city{Ulsan}
  \country{Republic of Korea}
}
\email{tlawodbs1170@unist.ac.kr}

\author{Seonjin Na}
\affiliation{%
  \institution{NVIDIA}
  \city{Santa Clara}
  \state{CA}
  \country{USA}
}
\email{sna@nvidia.com}

\author{Taesik Gong}
\affiliation{%
  \institution{UNIST}
  \city{Ulsan}
  \country{Republic of Korea}
}
\email{taesik.gong@unist.ac.kr}

\renewcommand{\shortauthors}{Park et al.}
\newcommand{\tbd}[1]{\textcolor{red}{#1}}

\begin{abstract}
Looped Transformers reduce the memory required for model weights by repeatedly applying the same Transformer blocks, at the cost of increased decoding latency on mobile devices. Existing methods reduce this latency by drafting tokens for parallel verification, but sequential dependencies between draft tokens limit the parallel processing capacity of mobile neural processing units (NPUs). Moreover, executing these computations at different loop depths in a single NPU call incurs additional key-value (KV) cache access costs. To address this, we present \textbf{\systemname{}}, a system that losslessly accelerates Looped Transformer decoding on mobile NPUs by increasing parallelism while accounting for loop-specific execution costs. \systemname{} retrieves previously generated tokens and intermediate-loop predictions to draft multiple tokens without successive model predictions. It adaptively defers the remaining loops of confident tokens and computes them later at the same loop depth. We evaluate \systemname{} using three models across four benchmarks on two commodity smartphones. \systemname{} achieves overall speedups of 3.30--5.72$\times$ over vanilla autoregressive decoding and 2.22--3.88$\times$ over the strongest self-speculative decoding baselines while producing identical token sequences.
\end{abstract}



\maketitle
\fancypagestyle{noheader}{\fancyhf{}\renewcommand{\headrulewidth}{0pt}\fancyfoot[C]{\footnotesize\thepage}}
\pagestyle{noheader}
\thispagestyle{noheader}

\section{Introduction}
\label{sec:introduction}

Recent advances in large language models (LLMs) have increased interest in running them directly on mobile devices~\cite{liu2024mobilellm,xu2025fastnpu}. On-device LLMs allow personal assistants to answer questions and summarize messages without sending sensitive data to remote servers. However, limited memory and computational resources on mobile devices make low-latency LLM inference challenging.

Recently, Looped Transformers~\cite{saunshi2025reasoning,bae2025mixture,fu2026think,mcleish2026retrofit} offer a promising approach to reducing the memory required for model weights. Unlike conventional Transformers, they increase computational depth without adding parameters by repeatedly applying the same set of Transformer blocks. Models such as Ouro and Huginn have shown strong reasoning capabilities with fewer parameters~\cite{zhu2025ouro,geiping2025recurrent}. Recent reports suggest that high-performing state-of-the-art commercial LLMs have also adopted the Looped Transformer architecture~\cite{kahn2026astra,zai2026glm54}. Despite their smaller weight footprint, Looped Transformers incur high decoding latency due to repeated layer execution. For example, Ouro-1.4B achieves accuracy comparable to Qwen3-4B with fewer parameters, but its per-token decoding latency is about 60\% higher (\S\ref{sec:looped-transformer}).

To reduce the decoding latency of Looped Transformers, recent studies such as LoopSpec~\cite{cho2026loopspec} and WaveFront Decoding~\cite{ha2026wavefront} have explored self-speculative decoding~\cite{geiping2025recurrent}. These methods use intermediate-loop predictions as draft tokens for subsequent positions and execute the remaining loops for verification. Since all loops share the same weights, drafting and verification computations at different token positions and loop depths can be processed together in a single forward pass. However, the benefits of existing self-speculative decoding methods are limited on mobile neural processing units (NPUs), which are designed for efficient inference under tight power budgets~\cite{xu2025fastnpu,hao2026mobiletesttime}. Our characterization shows that LoopSpec and WaveFront Decoding achieve speedups of 2.88$\times$ and 2.79$\times$ over autoregressive decoding (Vanilla) on GPU, but only 1.78$\times$ and 1.68$\times$ on NPU, respectively (\S\ref{sec:motivation}). 

To understand this performance gap, we characterize how existing self-speculative decoding methods execute on the most widely used Qualcomm Hexagon NPU and make two observations (\S\ref{sec:motivation}).
First, existing methods utilize at most 12.5\% of the matrix multiplication unit's input rows on average. Since each draft prediction requires the preceding draft token as input, only a few token positions can be processed in parallel. Second, with the same number of input rows, processing queries from different loop depths incurs up to 114\% higher NPU call latency than processing them from the same loop depth. This is because the NPU must load and prepare a separate key-value (KV) cache for each loop depth.


To address these problems, we present \textbf{\systemname{}}, a system that accelerates Looped Transformer decoding on mobile NPUs. The system consists of three components. During drafting, \emph{\method{1}} retrieves previously observed token sequences and intermediate-loop predictions to draft multiple tokens. This enables parallel execution at multiple token positions, improving matrix multiplication unit utilization. During NPU execution, \emph{\method{2}} defers the remaining loop computations and continues decoding with the intermediate-loop prediction. It groups deferred computations at the same loop depth to minimize KV cache access overhead. Throughout this process, \emph{\method{3}} balances the input row allocation between drafting and deferred loop computations to avoid inefficient resource allocation. Together, \systemname{} defers rather than skips loop computations and accepts tokens only after final-loop verification to preserve decoding output.


We evaluate \systemname{} using three Looped Transformer models (Ouro-1.4B, Huginn-3.5B, and Raven-OLMo-1.35B with 4, 8, and 32 loops, respectively) across four benchmarks (GSM8K, MATH500, HumanEval+, and MBPP+) on two smartphones with different generations of Qualcomm Hexagon NPUs (Samsung Galaxy S26 Ultra and Xiaomi 15 Ultra). \systemname{} achieves 3.30--5.72$\times$ speedup over Vanilla and 2.22--3.88$\times$ over the fastest evaluated baselines while producing identical token sequences. Through detailed analysis of NPU execution, we find that \systemname{} reduces NPU calls per accepted token by 82.5--86.3\%. \systemname{} achieves these improvements with only a 6.2\% increase in peak DRAM usage. Furthermore, it reduces total decoding energy consumption by 70--73\%.

\section{Background and Motivation}
\label{sec:background}

\subsection{Looped Transformer}
\label{sec:looped-transformer}
\begin{figure}[t]
    \centering
    \captionsetup[subfigure]{
        font=footnotesize,
        labelfont=normalfont,
        textfont=normalfont,
        justification=centering,
        skip=2pt
    }
    \begin{subfigure}[t]{0.3462\columnwidth}
        \centering
        \includegraphics[width=\linewidth]{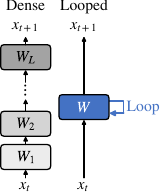}
        \caption{Dense vs. Looped Transformer.}
    \end{subfigure}\hfill
    \begin{subfigure}[t]{0.6238\columnwidth}
        \includegraphics[width=\linewidth]{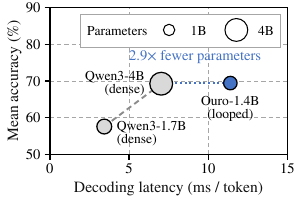}
        \captionsetup{oneside,margin={0.169\linewidth,0.025\linewidth}}
        \caption{Accuracy vs. latency.}
    \end{subfigure}
    \caption{(a) Dense vs.\ Looped Transformer. (b) Accuracy, decoding latency, and parameter count of dense and Looped Transformers.}
    \label{fig:looped_structure}
\end{figure}

\noindent\textbf{Looped Transformer architecture.} A Looped Transformer repeatedly applies the same Transformer block to each token, increasing computational depth without adding parameters~\cite{zhu2025ouro,geiping2025recurrent,mcleish2026retrofit}. Each repetition is called a loop, and its output serves as the input to the next loop. Figure~\ref{fig:looped_structure}(a) illustrates the difference between conventional dense Transformers~\cite{vaswani2017attention} and Looped Transformers. By sharing weights across loops, Looped Transformers can achieve comparable accuracy to larger dense models with fewer parameters~\cite{zhu2025ouro}. This feature makes Looped Transformers promising for memory-constrained environments, such as mobile devices. However, weight sharing increases the number of loops, leading to higher computational costs and per-token decoding latency. As illustrated in Figure~\ref{fig:looped_structure}(b), a Looped Transformer (Ouro-1.4B) achieves comparable accuracy to dense Transformers (Qwen3-4B) with fewer parameters, but its per-token decoding latency is about 60\% higher.


\begin{figure}[t]
    \centering
    \includegraphics[width=0.85\linewidth]{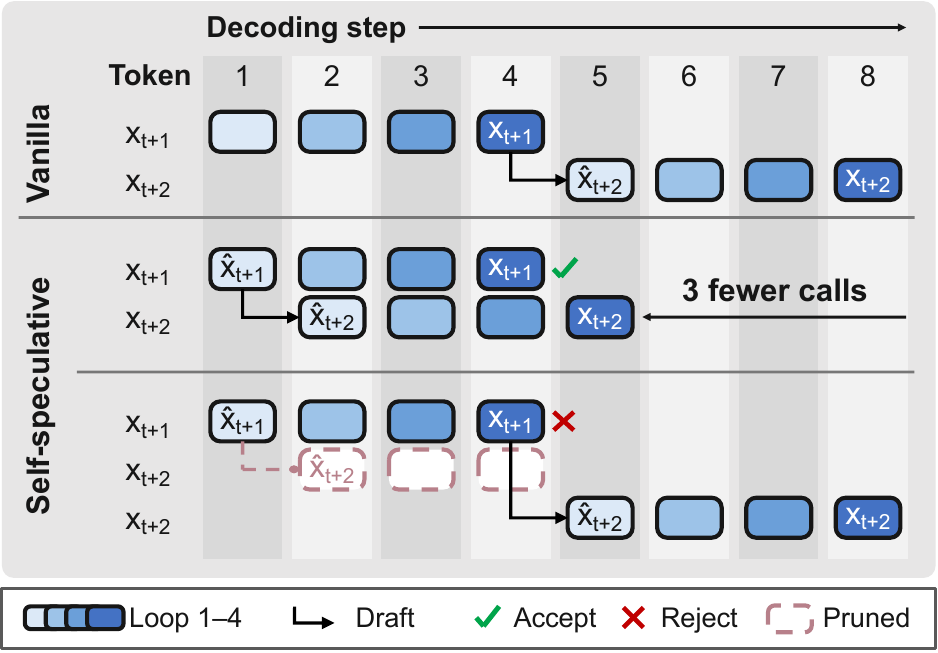}
    \caption{Vanilla vs. self-speculative decoding on a Looped Transformer with four loops.}
    \label{fig:looped_selfspec_decoding}
\end{figure}

\noindent\textbf{Existing methods for accelerating Looped Transformers.} Speculative decoding has been used as a popular approach to accelerate LLM decoding~\cite{leviathan2023speculative}, where a small draft model proposes several tokens, and the target large model verifies them in parallel in a single forward pass. In self-speculative decoding, the target model performs both drafting and verification. Recent studies apply this self-speculative decoding to Looped Transformers for acceleration~\cite{cho2026loopspec,ha2026wavefront}. As illustrated in Figure~\ref{fig:looped_selfspec_decoding}, a Looped Transformer can use intermediate-loop predictions as draft tokens, while the remaining loops verify them. In addition, since all loops share the same weights, it can draft and verify multiple tokens at different loop depths in a single forward pass.   

\subsection{Looped Transformers on Mobile NPUs}
\label{sec:motivation}

In mobile systems-on-chip (SoCs), 
NPUs are widely used to accelerate neural network inference on mobile devices while keeping power consumption low~\cite{mahurin2023hexagon,xu2025fastnpu}. 
Mobile NPUs are well suited to running Looped Transformers, as they share weights across loops, and an NPU can apply the same weight matrix to multiple input rows in a single matrix multiplication. We therefore characterize how Looped Transformers run on mobile NPUs and the performance of existing acceleration methods.

\noindent\textbf{NPU characteristics.} Mobile NPUs use dedicated hardware for matrix and vector operations. We focus on Qualcomm Hexagon NPUs, which are widely used for LLM inference on mobile platforms~\cite{xu2025fastnpu,hao2026mobiletesttime,wang2026diffusionnpu}. They use Hexagon Matrix eXtensions (HMX) for matrix multiplications in linear projections and attention~\cite{qualcomm2026hmx,hao2026mobiletesttime}, and Hexagon Vector eXtensions (HVX) for softmax, normalization, and element-wise operations. These units use a small on-chip memory called Vector Tightly Coupled Memory (VTCM) to store data needed for computation. Data such as model weights are transferred from DRAM to VTCM via direct memory access (DMA) before the compute units use them~\cite{hao2026mobiletesttime}.
For inference on Hexagon NPUs, Qualcomm AI Engine Direct (QNN) compiles an LLM into a static graph with fixed input dimensions~\cite{qualcomm_qnn}. During graph execution, HMX applies the same weight matrix to multiple input rows in parallel. It performs matrix multiplications using 32-by-32 tiles~\cite{qualcomm2026hmx,hao2026mobiletesttime}. With this tile-based execution, adding rows within a tile does not significantly increase execution latency. For example, on the Qualcomm Snapdragon 8 Elite (SM8750) NPU, an FFN down projection takes approximately 1.2--1.3~ms for both 4 and 28 input rows~\cite{wang2026diffusionnpu}. Therefore, processing multiple rows together can reduce the average matrix execution time per row.

\begin{figure}[t]
    \centering
    \captionsetup[subfigure]{
        font=footnotesize,
        labelfont=normalfont,
        textfont=normalfont,
        justification=centering,
        skip=2pt
    }
    \begin{subfigure}[t]{0.5504\columnwidth}
        \centering
        \includegraphics[width=\linewidth]{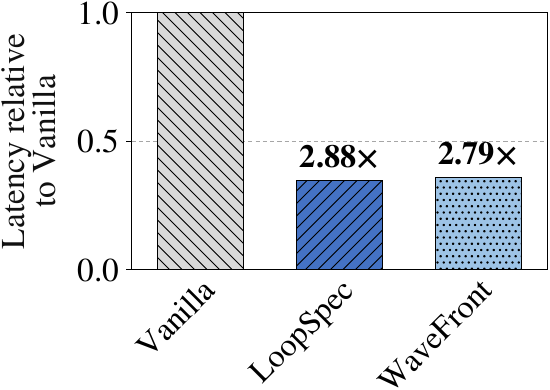}
        \captionsetup{margin={0.235\columnwidth,0pt}}%
        \caption{GPU.}
    \end{subfigure}\hfill
    \begin{subfigure}[t]{0.4196\columnwidth}
        \centering
        \includegraphics[width=\linewidth]{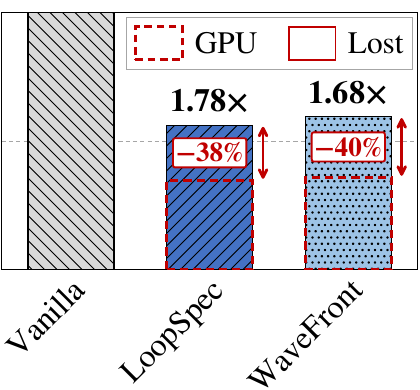}
        \caption{NPU.}
    \end{subfigure}
    \caption{Ouro-1.4B per-token latency relative to Vanilla on each device. Dashed lines mark GPU values.}
    \label{fig:gpu_npu_latency}
\end{figure}

{\emergencystretch=1em
\noindent\textbf{GPU–NPU performance comparison.} Existing self-speculative decoding methods accelerate Looped Transformers on GPUs, but their benefits are limited on mobile NPUs. To examine this gap, we evaluate two representative methods, LoopSpec and WaveFront Decoding~\cite{cho2026loopspec,ha2026wavefront}, using Ouro-1.4B on an NVIDIA RTX PRO 6000 GPU and the mobile NPU of a Samsung Galaxy S26 Ultra. Figure~\ref{fig:gpu_npu_latency} shows their per-token decoding latency, normalized to Vanilla on each device. LoopSpec and WaveFront Decoding achieve speedups of 2.88$\times$ and 2.79$\times$ on the GPU, respectively, compared with 1.78$\times$ and 1.68$\times$ on the mobile NPU. We further analyze how these methods process multiple query rows on the NPU and access loop-specific KV caches.\par}

\begin{figure}[t]
    \centering
    \captionsetup[subfigure]{
        font=footnotesize,
        labelfont=normalfont,
        textfont=normalfont,
        justification=centering,
        skip=2pt
    }
    \begin{subfigure}[t]{0.4742\columnwidth}
        \centering
        \includegraphics[width=\linewidth]{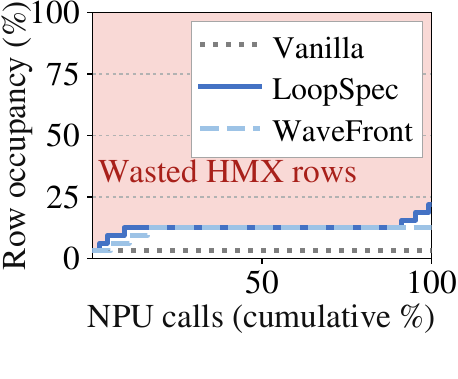}
        \caption{HMX input row utilization.}
    \end{subfigure}\hfill
    \begin{subfigure}[t]{0.4958\columnwidth}
        \centering
        \includegraphics[width=\linewidth]{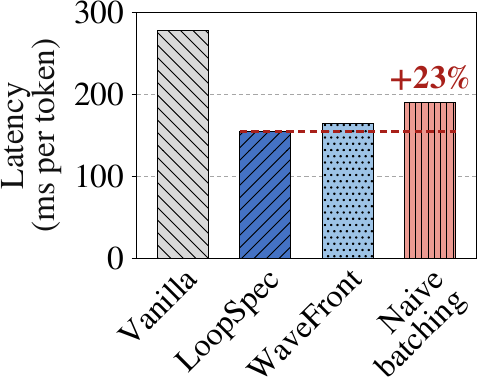}
        \caption{Latency of naive batching.}
    \end{subfigure}

    \caption{(a) HMX input row utilization per NPU call. (b) Per-token decoding latency of existing methods and naive batching.}
    \label{fig:hmx-utilization}
\end{figure}

\noindent\textbf{Observation 1: Limited HMX input row utilization.} As shown in Figure~\ref{fig:hmx-utilization}(a), LoopSpec and WaveFront Decoding utilize only 12.5\% and 11.5\% of the HMX input rows on average, respectively. Vanilla utilizes only 3.1\% of the HMX input rows in every call.
This limited HMX input row utilization results from sequential dependencies between draft tokens in existing self-speculative decoding methods (Figure~\ref{fig:looped_selfspec_decoding}). As described in \S\ref{sec:looped-transformer}, these methods use intermediate-loop predictions to generate draft tokens for subsequent token positions. For example, predicting $x_{t+2}$ requires the draft token $\hat{x}_{t+1}$ as input, and predicting $x_{t+3}$ similarly requires $\hat{x}_{t+2}$. Therefore, each drafting step starts processing only one new token position, while earlier positions execute the remaining loops for verification. The number of query rows available for each NPU call is thus limited to token positions with unfinished loop computations. When a draft is rejected, computations already performed at subsequent positions are discarded. 

A naive way to fill the unused HMX input rows is to draft multiple subsequent tokens from first-loop predictions and verify them together in a single batch, which we refer to as \emph{naive batching}. However, as shown in Figure~\ref{fig:hmx-utilization}(b), naive batching increases per-token decoding latency by 23\% over LoopSpec. Naive batching raises row occupancy, but it does not make decoding faster. This is because each subsequent draft token depends on an unverified first-loop prediction, so errors may accumulate in later draft tokens. Therefore, draft tokens are rejected more often, and the rows filled with their computations are wasted. 

\begin{figure}[t]
    \centering
    \includegraphics[width=0.7\columnwidth]{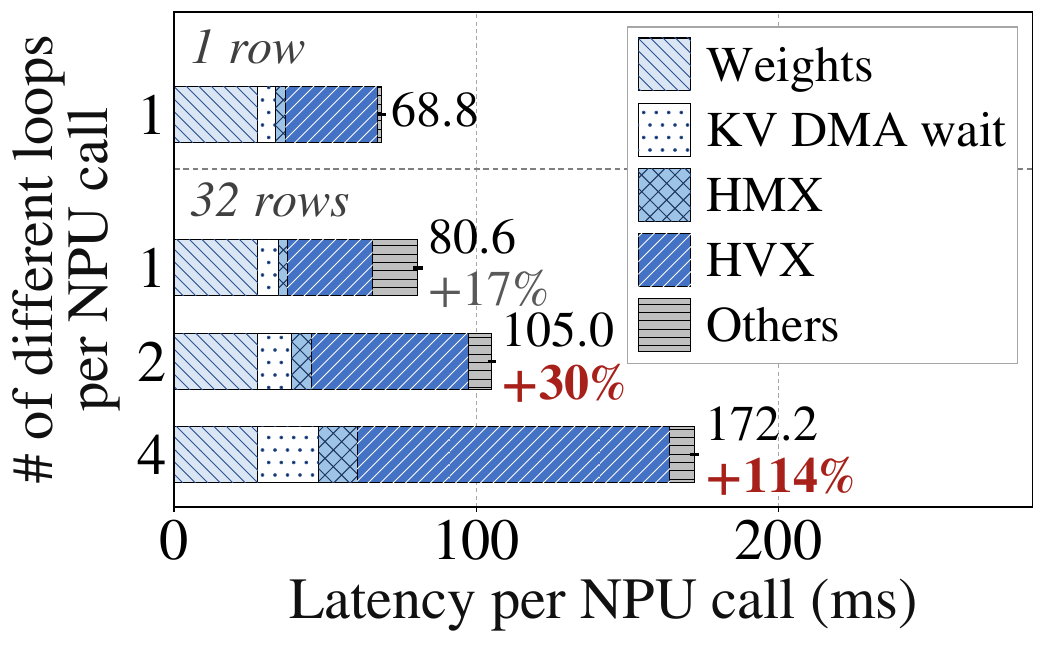}
    \caption{Latency per NPU call of Ouro-1.4B. Percentages show the increase from adding rows with one KV cache or adding KV caches with 32 rows.}
    \Description{Stacked bars show time spent on weights, other operations, KV DMA, HMX, and HVX. At 32 rows, latency rises from 80.6 ms with one cache to 105.0 ms with two and 172.2 ms with four.}
    \label{fig:multi_kv_cost}
\end{figure}

\noindent\textbf{Observation 2: Cross-loop KV cache overhead.} 
We also find that, even when HMX processes the same number of query rows, decoding latency increases with the number of distinct loop depths in a single NPU call.
Figure~\ref{fig:multi_kv_cost} compares latency per NPU call with a single HMX input row versus all 32 rows, varying the number of distinct loops processed per call. When all computations belong to the same loop depth, the latency per NPU call increases by only 11.8~ms, from 68.8 to 80.6~ms (+17\%).
However, when the same 32 rows come from two and four different loops, latency increases to 105.0~ms (+30\%) and 172.2~ms (+114\%), respectively. This is because each loop of a Looped Transformer should refer to its own KV cache; before HMX computes attention, the NPU loads each loop's KV cache into VTCM, and HVX transposes and repacks it into the layout HMX operates on. When all rows come from the same loop depth, this preparation is performed once and shared by every row. However, when the rows come from different loops, it is repeated for each loop, mainly increasing DMA and HVX overhead.

\subsection{Design Implications}
The aforementioned observations reveal limitations of existing Looped Transformer acceleration methods on mobile NPUs, leading to three design implications and challenges for reducing decoding latency.

\noindent\textbf{Utilizing HMX input rows with parallel drafting.} As shown in Observation~1, sequential dependencies between draft tokens in existing self-speculative decoding methods limit HMX input row utilization. Although naive batching improves row utilization, successive first-loop predictions lead to error accumulation and wasted computation. Therefore, drafting should enable parallel processing across multiple token positions while limiting error accumulation.

\noindent\textbf{Reducing loop heterogeneity within an NPU call.} As shown in Observation~2, even with the same number of HMX input rows, batching computations from different loop depths in a single NPU call incurs additional KV cache access overhead. To reduce this overhead, computations within each NPU call should be aligned at the same loop depth.

\noindent\textbf{Runtime balancing of HMX input row utilization.} To effectively utilize the limited HMX input rows, it is necessary to determine which computations to execute in a single NPU call. As decoding progresses, the available batching opportunities and their expected time savings change. Therefore, HMX input row allocation should be dynamically adjusted based on measured NPU execution times to minimize decoding latency.

\section{Design}
\label{sec:design}

\subsection{Overview}

\begin{figure}[htbp]
  \centering
  \includegraphics[width=\columnwidth]{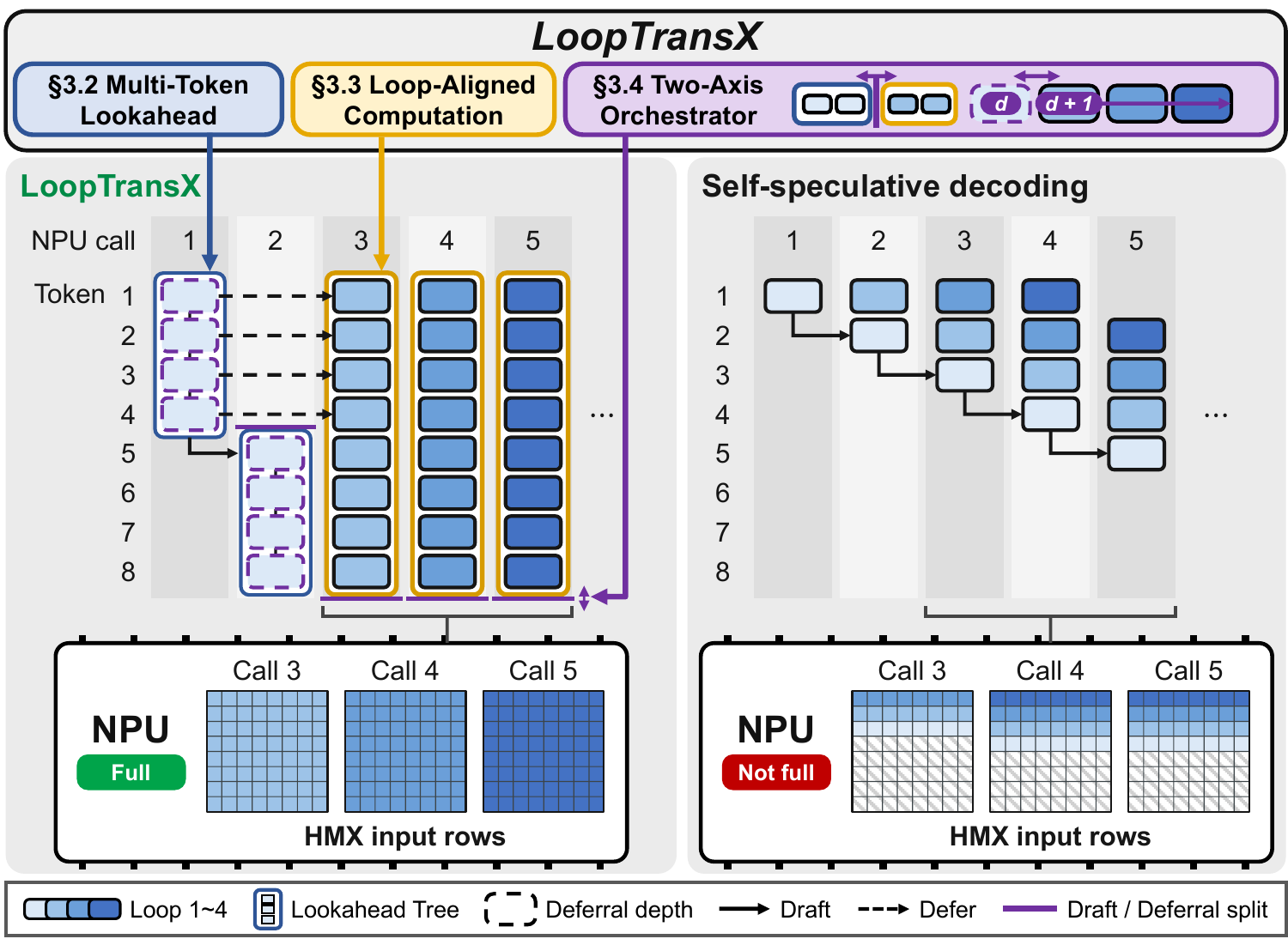}
  \caption{Overview of \systemname{} and comparison with existing self-speculative decoding.}
  \Description{\methodbatchdrafting{} places candidate token rows in an NPU call. \methoddelayedverification{} groups deferred loops and checks earlier predictions. The \methodorchestrator{} selects the exit loop and confidence threshold and divides the available rows between drafting and verification.}
\label{fig:overview}
\end{figure}

\systemname{} accelerates Looped Transformer decoding on mobile NPUs by increasing parallel-execution opportunities while accounting for loop-specific execution costs, without changing the decoding output (Figure~\ref{fig:overview}). \systemname{} consists of three major components below.


\emph{\methodbatchdrafting{}} (\S\ref{sec:batch-drafting}) constructs a Lookahead Tree from past token sequences and intermediate-loop predictions without successive model predictions. This improves HMX input row utilization and allows queries at multiple token positions to share weight transfers.

\emph{\methoddelayedverification{}} (\S\ref{sec:delayed-verification}) allows tokens to defer their remaining loop computations and batches the deferred computations at the same loop depth across token positions. This reduces the KV cache loading and preparation overhead caused by batching computations from different loops.


\emph{\methodorchestrator{}} (\S\ref{sec:orchestrator}) allocates HMX input rows between \method{1} and \method{2} based on expected time savings and cross-loop KV cache access costs. It also adjusts the deferral depth and confidence threshold to balance the time savings.

\subsection{\method{1}}
\label{sec:batch-drafting}

\begin{figure}[htbp]
  \centering
  \includegraphics[width=\columnwidth]{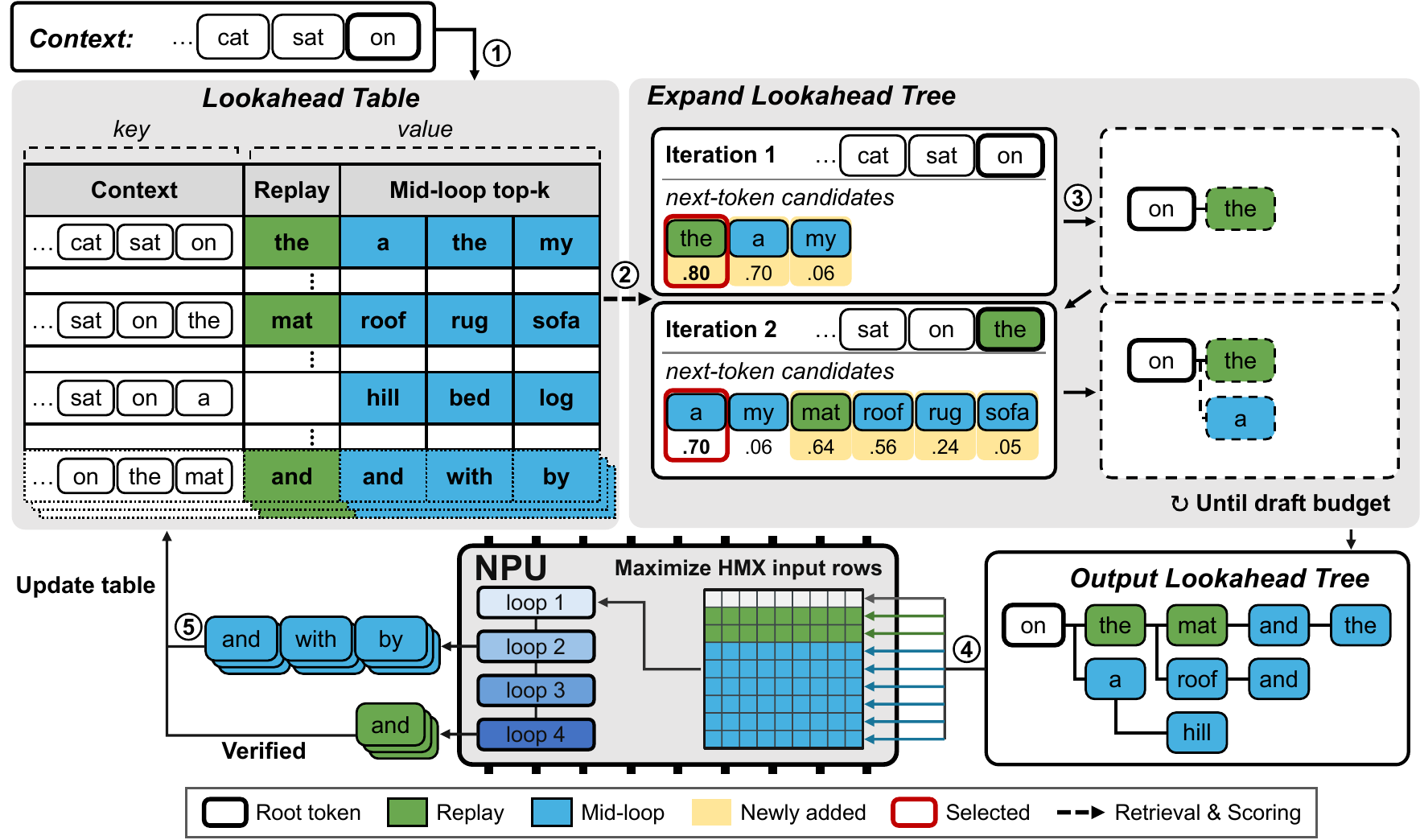}
  \caption{Workflow of \method{1}.}
  \label{fig:design-batching}
\end{figure}
Existing self-speculative decoding methods do batch drafting and verification but underutilize HMX input rows (Observation~1 in \S\ref{sec:motivation}). In these methods, draft tokens have a sequential dependency, as each prediction requires the preceding draft token as input. This dependency limits the number of tokens available for parallel verification, even though HMX can process additional input rows with similar execution time. Our insight is that retrieving previously generated or predicted tokens for recurring contexts enables drafting at multiple token positions without sequential model predictions. 
\systemname{} stores these tokens in a \emph{Lookahead Table} and extends the current context with each retrieved token to search for subsequent drafts. \systemname{} then builds a \emph{Lookahead Tree} (Figure~\ref{fig:design-batching}) to process multiple token positions in parallel.

\noindent\textbf{Lookahead Table construction.} The Lookahead Table stores previously observed contexts as keys and two types of draft tokens as values (\emph{replay tokens} and \emph{mid-loop tokens}). Replay tokens are tokens previously observed in the prompt or generated sequences. When the current context matches a key, \systemname{} retrieves the corresponding replay tokens. However, using replay tokens alone limits drafting to previously observed sequences. To expand the set of draft candidates, \systemname{} also uses past model predictions. The recurrent structure of Looped Transformers allows \systemname{} to obtain additional draft candidates from intermediate-loop outputs. Therefore, \systemname{} stores the top-$k$ intermediate-loop predictions as \emph{mid-loop tokens}. This design also aligns well with \method{2}~(\S\ref{sec:delayed-verification}), which uses intermediate-loop predictions to advance decoding.

For each token type (replay or mid-loop), \systemname{} finds the longest context of the current token sequence that matches the keys in the Lookahead Table~(\textcircled{\scriptsize 1}). We refer to this search as a \emph{lookup} and the number of matching tokens as the \emph{context match length}. In the example in Figure~\ref{fig:design-batching}, a lookup with the context ``cat sat on'' returns ``the'' as a replay token and ``a'', ``the'', and ``my'' as mid-loop tokens. To limit memory overhead, \systemname{} resets the Lookahead Table for each prompt.

\noindent\textbf{Draft token scoring.} To make effective use of the limited HMX input rows, \systemname{} prioritizes draft tokens that are more likely to be selected by the model, scoring each retrieved token based on its past hit rate~(\textcircled{\scriptsize 2}). A \emph{hit} occurs when a draft token matches the token selected by the model. Let $h$ be the number of hits and $c$ be the total number of hits and misses. We define the \emph{draft hit rate} as $r=(h+1)/(c+2)$, using Laplace smoothing to avoid extreme estimates. \systemname{} maintains separate hit rates by token type and context match length. For mid-loop tokens, it maintains a separate hit rate for each prediction rank. Note that a draft token at a later position is useful only if the model also selects its preceding draft tokens. \systemname{} therefore defines the \emph{path score} as $S=S_{\mathrm{parent}}\times r$. $S_{\mathrm{parent}}$ denotes the path score of the parent node, and $r$ is the draft hit rate of the current token. In iteration~2 of Figure~\ref{fig:design-batching}, ``roof'' has a draft hit rate of $0.70$. Since its preceding draft token ``the'' has a path score of $0.80$, the path score of ``roof'' is $0.80 \times 0.70 = 0.56$.

\noindent\textbf{Lookahead Tree construction.} To efficiently utilize the limited HMX input rows, \systemname{} organizes draft tokens into a Lookahead Tree. Each path of the tree represents a possible sequence of draft tokens. When multiple paths share preceding tokens, the tree avoids computing them separately, leaving more HMX row budget for other draft tokens.

\systemname{} initializes the Lookahead Tree with the \emph{root token} $v_0$, the last token of the current context. Let $B$ be the \emph{draft budget}, the maximum number of draft tokens determined by the \emph{Two-Axis Orchestrator} (\S\ref{sec:orchestrator}). This budget is limited by the number of HMX input rows available for drafting. Let $\mathcal{D}$ denote the set of draft nodes in the Lookahead Tree and $S(v)$ denote the path score of draft token $v$. \systemname{} maximizes the total path score within the draft budget:

\begin{equation}
    \max_{\mathcal{D}} \sum_{v\in\mathcal{D}} S(v),
    \quad \mathrm{s.t.}\ |\mathcal{D}|\leq B.
    \label{eq:tree-objective}
\end{equation}

\systemname{} initializes the draft candidate set $\mathcal{C}$ with draft tokens retrieved for the current context. At each iteration, \systemname{} ranks the candidates across all paths by their path scores and selects the highest-scoring candidate:

\begin{equation}
    v^* = \arg\max_{v \in \mathcal{C}} S(v).
    \label{eq:draft-selection}
\end{equation}

\systemname{} moves $v^*$ from $\mathcal{C}$ to the tree, appends its token to the corresponding sequence, and adds newly retrieved candidates to $\mathcal{C}$~(\textcircled{\scriptsize 3}). This process repeats until the draft budget is reached or $\mathcal{C}$ is empty. In Figure~\ref{fig:design-batching}, \systemname{} first adds ``the'' with a path score of $0.80$. In the second iteration, ``a'' ($0.70$) from the previous lookup is selected over the newly retrieved ``mat'' ($0.64$). In the third iteration, ``mat'' has the highest path score and is added as a child of ``the''.

\noindent\textbf{Lookahead Tree allocation on NPU.} \systemname{} assigns the root token and each selected draft node to a separate HMX input row of a precompiled graph (nine rows in Figure~\ref{fig:design-batching}~\textcircled{\scriptsize 4}). Within each loop, HMX processes these rows in parallel using the same weights loaded into VTCM, avoiding separate weight DMA transfers for each query. If the prediction from the root matches a draft token at the next position, \systemname{} uses the prediction already computed for that draft token. This process repeats for subsequent matching draft tokens, allowing decoding to advance at multiple token positions without an additional NPU call at the same loop depth. \systemname{} updates the Lookahead Table with intermediate-loop predictions and verified tokens~(\textcircled{\scriptsize 5}).

\subsection{\method{2}}
\label{sec:delayed-verification}

\begin{figure}[htbp]
  \centering
  \includegraphics[width=\columnwidth]{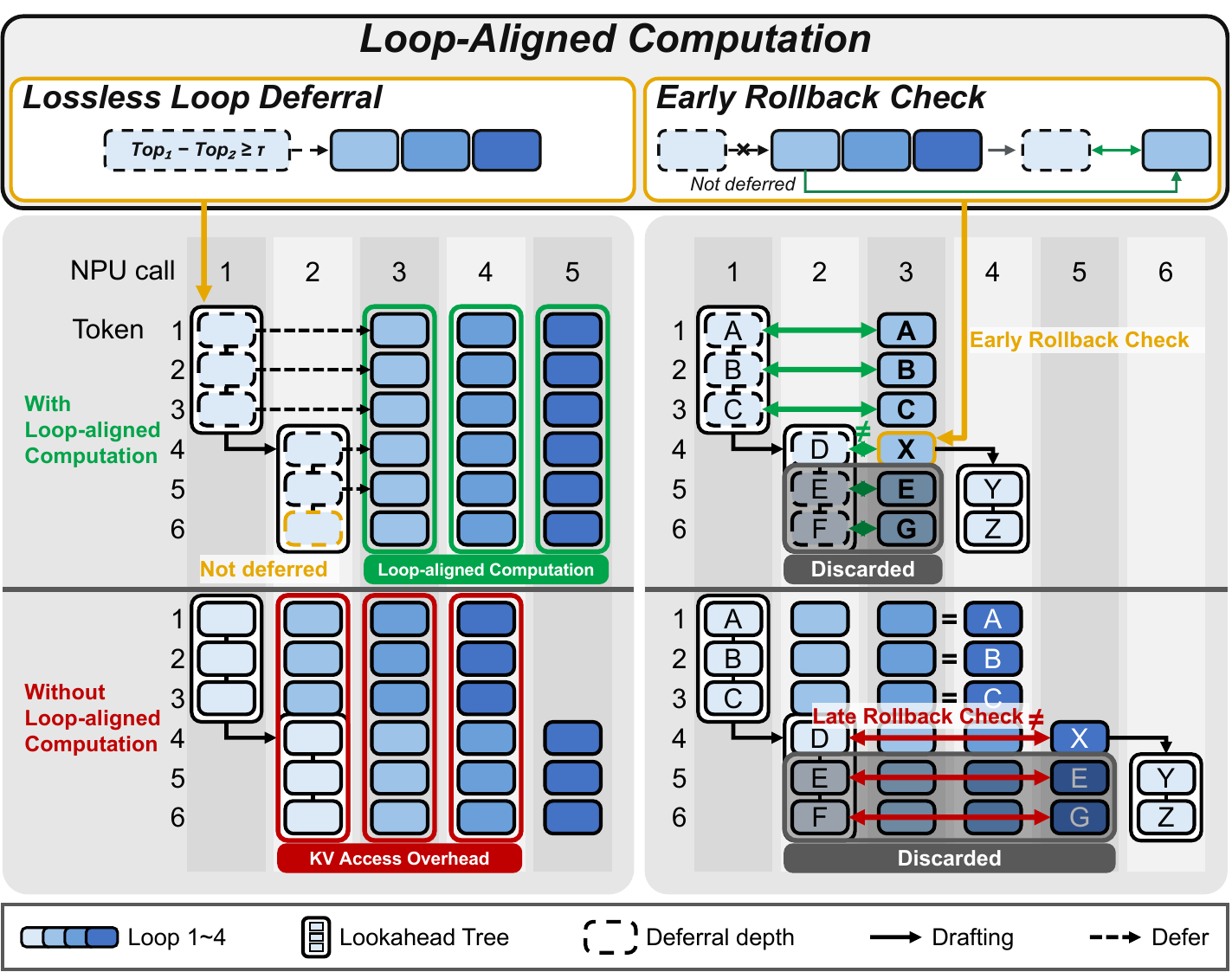}
  \caption{Workflow of \method{2}.}
\label{fig:design-delayed-verification}
\end{figure}

Existing self-speculative decoding methods use intermediate-loop predictions for drafting and execute the remaining loops for verification (Figure~\ref{fig:looped_selfspec_decoding}). These methods execute drafting and verification at different loop depths in a single NPU call, incurring additional HVX and KV cache memory access overhead (Observation 2). Our insight is that intentionally deferring the remaining loop computations allows multiple token positions to be processed together at the same loop depth, reducing KV cache access costs. To enable such \emph{loop-aligned} computation, \systemname{} continues decoding with intermediate-loop predictions.

\noindent\textbf{Lossless loop deferral.}
Looped Transformers repeatedly apply the same set of Transformer layers. This recursive design allows Looped Transformers to obtain intermediate-loop token predictions. Previous early-exit methods use these intermediate-loop predictions to skip the remaining loop computations, reducing latency at the cost of potential accuracy loss~\cite{geiping2025recurrent,bae2025relaxed,zhu2025ouro}. \systemname{} instead repurposes the recursive design to defer these computations rather than skipping them and executes them together at the same loop depth, which we call \emph{\method{2}}. This allows queries at the same loop depth to share KV cache loading via DMA and preparation with HVX. Although \systemname{} uses intermediate-loop predictions to advance decoding, it completes all remaining loops and accepts tokens only after final-loop verification. We call this approach \emph{Lossless Loop Deferral}, as it preserves Vanilla's decoding output. We refer to escaping at the intermediate loop as \emph{loop deferral} and tokens with deferred computations as \emph{deferred tokens} (Figure~\ref{fig:design-delayed-verification}).

Loop deferral at shallower loops provides more opportunities for \method{2} but may increase the risk of prediction mismatches. Since \systemname{} uses intermediate-loop predictions to draft subsequent tokens (\S\ref{sec:batch-drafting}), the computations of these draft tokens must be discarded if the intermediate-loop prediction differs from the final-loop prediction. With a small probability gap between the two highest-ranked tokens, a slight change in their probabilities can reverse their ranking. Therefore, \systemname{} uses this probability gap as the \emph{confidence margin} $m$.

The \emph{deferral depth} $d$ denotes the loop at which \systemname{} determines whether to defer the remaining computations. At this depth, \systemname{} compares the confidence margin $m$ with a \emph{confidence threshold} $\tau$. If $m \geq \tau$, it defers the remaining loop computations; otherwise, it continues execution to the final loop. In the latter case, executing the current token requires KV cache entries from preceding tokens at the same loop depth, some of which may not be available due to loop deferral. Rather than computing the missing KV entries in separate NPU calls, \systemname{} computes the preceding deferred tokens and the current token together in a single NPU call, sharing KV cache access costs. \method{3} (\S\ref{sec:orchestrator}) dynamically selects $d$ and $\tau$ and allocates HMX input rows between drafting and deferred loop computations.

Figure~\ref{fig:design-delayed-verification} (left) illustrates \method{2} in a model with four loops, with loop~1 selected as the deferral depth. \systemname{} defers the remaining loop computations of tokens~1--5 after executing loop 1 in the first two NPU calls. Since the confidence margin of token~6 is below the threshold, its loop-2 computation is executed together with those of tokens~1--5 in call~3. Calls~4 and~5 similarly execute the computations at loops~3 and~4, respectively. Without loop alignment, calls~2--4 access multiple loop-specific KV caches, whereas each call with loop alignment accesses only one.

\noindent\textbf{Early rollback check.} \systemname{} uses intermediate-loop predictions of deferred tokens to construct subsequent Lookahead Trees (\S\ref{sec:batch-drafting}) to maximize the HMX input row utilization. 
If a deferred loop already predicts a different token, waiting until the final loop to check for a mismatch can waste further computation on Lookahead Trees. The time spent on discarded computations may outweigh the time saved by \method{2}. Detecting such mismatches earlier can reduce this waste.

\systemname{} tracks the intermediate-loop prediction used to advance decoding. After executing each deferred loop, \systemname{} performs an \emph{early rollback check} by comparing its prediction with that of the preceding loop. Note that these loops are required for final verification, so the check requires no additional loop computations. If the two tokens differ, \systemname{} discards the hidden states and KV cache entries that depend on the earlier prediction (\emph{rollback}) and resumes decoding with the prediction from the deeper loop. We refer to a Lookahead Tree whose computation results are discarded during rollback as a \emph{discarded tree}. A token is accepted only when it matches the final-loop prediction.

Figure~\ref{fig:design-delayed-verification} (right) illustrates how early rollback checks reduce wasted computation. Without early rollback checks, the mismatch between D and X at token position~4 is detected at loop~4 in NPU call~5. By this point, all four loops have been executed at token positions~5 and~6, even though both positions depend on D. With early rollback checks, \systemname{} detects the mismatch at loop~2 in call~3 and discards the corresponding hidden states and KV cache entries before executing loops~3 and~4. The next Lookahead Tree is then constructed using X in call~4.


\subsection{\method{3}}
\label{sec:orchestrator}

\begin{figure}[htbp]
  \centering
  \includegraphics[width=\columnwidth]{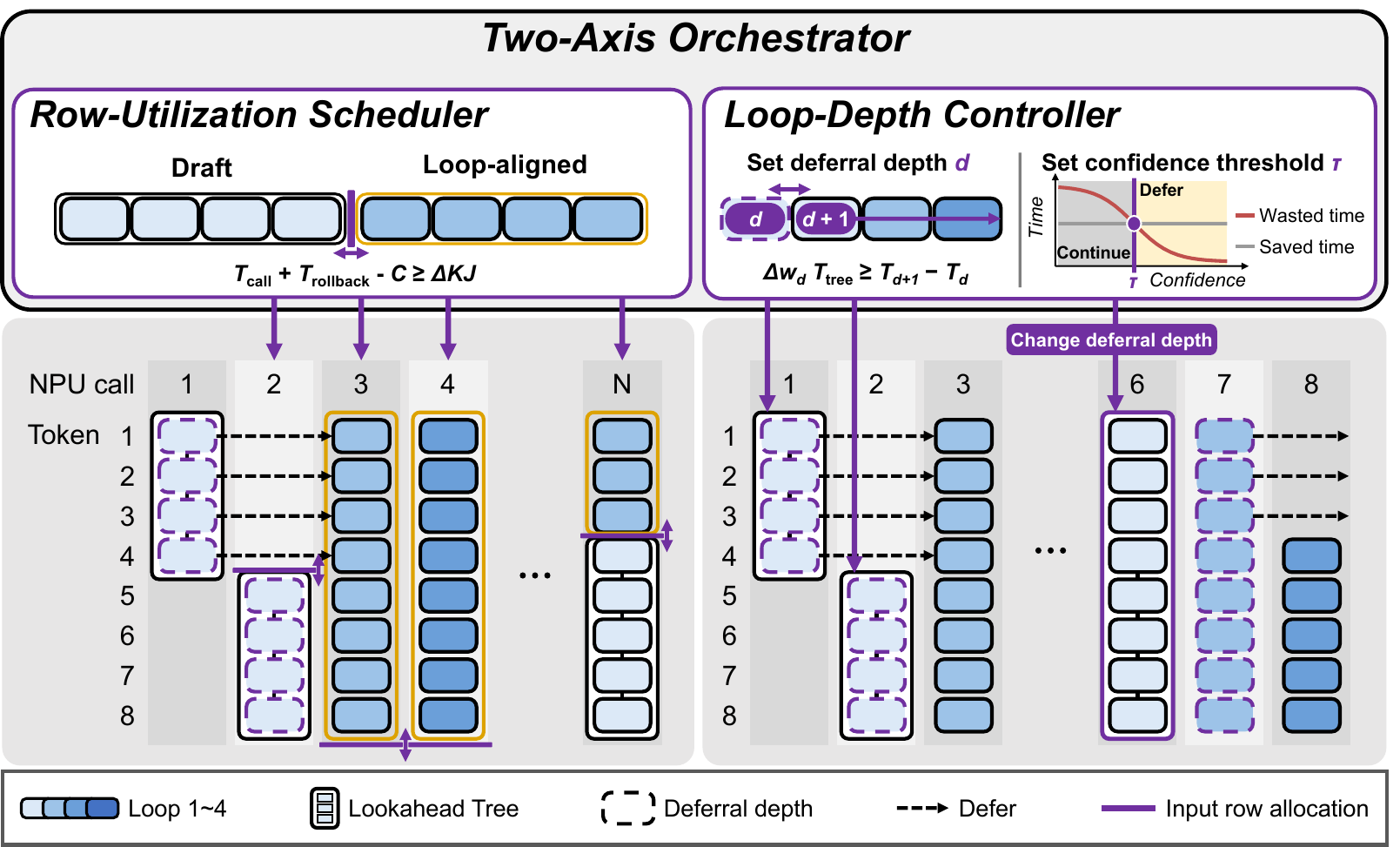}
  \caption{Workflow of \method{3}.}
\label{fig:design-orchestrator}
\end{figure}

\method{1} (\S\ref{sec:batch-drafting}) increases HMX input row utilization by processing more draft tokens in parallel. \method{2} (\S\ref{sec:delayed-verification}) reduces KV cache access costs by executing deferred loop computations together at the same loop depth. When the draft and deferred loop computations run in the same NPU call, they compete for limited HMX input rows. Furthermore, if these computations run at different loop depths, the NPU must access additional KV caches (Observation~2), leading to higher latency. We therefore design \emph{\method{3}} to coordinate the two methods and reduce decoding latency.

    


Figure~\ref{fig:design-orchestrator} illustrates the workflow of \methodorchestrator{}. The design has two axes.
\emph{(i) Row utilization.} The \emph{Row-Utilization Scheduler} allocates HMX input rows between \method{1} and \method{2}, weighing expected time savings against additional KV cache access costs.
\emph{(ii) Loop depth.} The \emph{Loop-Depth Controller} adjusts the deferral depth and confidence threshold by weighing the time saved by \method{2} against expected rollback costs.


\noindent\textbf{Row-Utilization Scheduler.}
\method{1} and \method{2} compete for the limited HMX input rows in each NPU call. This creates a clear trade-off: allocating more HMX input rows to deferred loop computations can reduce future NPU calls but leaves fewer rows for drafting and may incur additional KV cache access costs. Therefore, the \emph{Row-Utilization Scheduler} balances HMX input row allocation between the two methods based on their expected time savings and additional KV cache access costs.

The scheduler defines a \emph{group} as a set of deferred loop computations at the same loop depth. It treats each group as a single scheduling unit so that its queries can share KV cache loading and preparation. The scheduler compares expected time savings from allocating HMX input rows to drafting and group computation.
Allocating more rows for drafting can increase the number of accepted tokens. Let $\Delta K$ denote the difference in the expected number of accepted tokens between drafting alone and executing drafting alongside group computation. Given the average NPU time $J$ per accepted token, the corresponding time savings are estimated as $\Delta KJ$. The scheduler estimates $\Delta K$ from previous draft paths. 
On the other hand, allocating rows for group computation can reduce future NPU calls and avoid wasted computations through earlier rollback checks. We denote the corresponding time savings as $T_{\mathrm{call}}$ and $T_{\mathrm{rollback}}$, respectively.

Executing drafting and group computations at different loop depths requires additional DMA transfers and HVX preparation for separate KV caches. We denote this resulting increase in NPU execution time as $C$. The scheduler gives priority to group computation when the following condition holds and to drafting otherwise:
\begin{equation}
    \underbrace{T_{\mathrm{call}}+T_{\mathrm{rollback}} - C}_{\substack{\text{Time savings from}\\\text{group computation}}}
    \geq
    \underbrace{\Delta KJ}_{\substack{\text{Time savings from}\\\text{additional drafting}}}.
    \label{eq:row-scheduler}
\end{equation}

The scheduler operates before constructing each Lookahead Tree and before each NPU call. The former determines the draft budget by balancing the expected time savings of drafting and group computation. The latter determines which groups to execute using the remaining HMX input rows, accounting for changes in their loop depths and completion status as decoding progresses. Since each QNN graph fixes the number of HMX input rows sharing each KV cache, \systemname{} precompiles graph variants with different row allocations. Before execution, \systemname{} selects the compatible graph with the lowest expected execution cost.

\noindent\textbf{Loop-Depth Controller.}
Deferring loop computations at shallower depths provides more opportunities for loop-aligned execution, while deferring at deeper depths can reduce rollback costs by reducing the number of discarded trees (\S\ref{sec:delayed-verification}). Before constructing each Lookahead Tree, the \emph{Loop-Depth Controller} balances this trade-off by adjusting the deferral depth. At the selected deferral depth, the controller also adjusts the confidence threshold $\tau$ to balance the time savings from loop deferral against the expected rollback cost.

Given the current deferral depth $d$, the controller evaluates whether increasing it to $d+1$ can reduce decoding latency. Increasing the deferral depth can save NPU time by reducing rollbacks and the resulting discarded trees. To estimate these time savings, the controller uses statistics from the $N$ Lookahead Trees constructed so far within the current prompt. By comparing predictions at $d$ and $d+1$, the controller estimates how many of these trees would be discarded at each deferral depth ($N_d$ and $N_{d+1}$, respectively). The expected reduction in the fraction of discarded trees is $\Delta w_d=(N_d-N_{d+1})/N$. Given the average NPU execution time per tree $T_{\mathrm{tree}}$, the expected time savings are estimated as $\Delta w_dT_{\mathrm{tree}}$. Increasing the deferral depth also requires executing one additional loop before decoding advances. Let $T_d$ denote the average NPU time required to process a Lookahead Tree up to depth $d$. The controller increases the deferral depth to $d+1$ when the expected time savings cover the additional execution cost:
\begin{equation}
    \underbrace{\Delta w_dT_{\mathrm{tree}}}_{\substack{\text{Reduction in}\\\text{rollback costs}}}
    \geq
    \underbrace{T_{d+1}-T_d}_{\substack{\text{Cost of executing}\\\text{one more loop}}}.
    \label{eq:deferral-depth}
\end{equation}

At the selected deferral depth $d$, the controller determines the confidence threshold $\tau$ by comparing the expected time savings from loop deferral with the expected rollback cost. Let $T_{\mathrm{save}}$ denote the expected NPU time savings from \method{2} and $T_{\text{waste}}$ denote the average NPU time wasted per rollback. Using statistics collected during decoding within the current prompt, the controller estimates the probability $p_d(m)$ that a prediction with confidence margin $m$ is rejected. The expected rollback cost is estimated as $p_d(m)T_{\text{waste}}$. Loop deferral is beneficial when the expected rollback cost is lower than $T_{\mathrm{save}}$; otherwise, continuing to the final loop is preferable. Since predictions with higher confidence margins are less likely to be rejected, the controller sets $\tau$ at the boundary between these two decisions, where the expected rollback cost equals the time savings:
\begin{equation}
    \underbrace{p_d(\tau)T_{\text{waste}}}_{\substack{\text{Expected}\\\text{rollback cost}}}
    =
    \underbrace{T_{\mathrm{save}}}_{\substack{\text{Time savings from}\\\text{loop deferral}}}.
    \label{eq:confidence-threshold}
\end{equation}
\begin{table*}[!ht]
  \caption{On-device decoding latency (ms/token) and speedup over Vanilla (in parentheses). $L$ denotes the number of loops. Accuracy is omitted because all methods produce identical token sequences.}
  \label{tab:accuracy}
  \centering
  \small
  \setlength{\tabcolsep}{3pt}
  \resizebox{\textwidth}{!}{%
  \begin{tabular}{llrrrrrrrrrr}
    \toprule
    & & \multicolumn{5}{c}{Galaxy S26 Ultra} & \multicolumn{5}{c}{Xiaomi 15 Ultra} \\
    \cmidrule(lr){3-7}\cmidrule(lr){8-12}
    Model & Method & GSM8K & MATH500 & HE+ & MBPP+ & Overall & GSM8K & MATH500 & HE+ & MBPP+ & Overall \\
    \midrule
    \multirow{4}{*}{\makecell[l]{Ouro-1.4B\\($L=4$)}}
    & Vanilla & 276.5 & 278.6 & 275.4 & 279.4 & 277.7 & 243.6 & 241.6 & 244.9 & 245.7 & 243.6 \\
    & LoopSpec & 162.0\,(1.71$\times$) & 160.1\,(1.74$\times$) & 149.4\,(1.84$\times$) & 154.6\,(1.81$\times$) & 156.3\,(1.78$\times$) & 165.9\,(1.47$\times$) & 169.3\,(1.43$\times$) & 155.5\,(1.57$\times$) & 163.5\,(1.50$\times$) & 163.9\,(1.49$\times$) \\
    & WaveFront & 175.5\,(1.58$\times$) & 173.3\,(1.61$\times$) & 151.7\,(1.82$\times$) & 163.5\,(1.71$\times$) & 165.6\,(1.68$\times$) & 180.7\,(1.35$\times$) & 179.3\,(1.35$\times$) & 156.6\,(1.56$\times$) & 168.6\,(1.46$\times$) & 171.0\,(1.42$\times$) \\
    & \textbf{\systemname{}} & \textbf{72.9}\,(\textbf{3.79}$\times$) & \textbf{75.9}\,(\textbf{3.67}$\times$) & \textbf{51.5}\,(\textbf{5.35}$\times$) & \textbf{72.6}\,(\textbf{3.85}$\times$) & \textbf{68.2}\,(\textbf{4.07}$\times$) & \textbf{79.7}\,(\textbf{3.05}$\times$) & \textbf{82.9}\,(\textbf{2.92}$\times$) & \textbf{54.9}\,(\textbf{4.46}$\times$) & \textbf{77.4}\,(\textbf{3.17}$\times$) & \textbf{73.7}\,(\textbf{3.30}$\times$) \\
    \midrule
    \multirow{4}{*}{\makecell[l]{Huginn-3.5B\\($L=8$)}}
    & Vanilla & 611.8 & 614.3 & 596.6 & 602.3 & 607.5 & 539.5 & 529.9 & 533.6 & 529.8 & 531.8 \\
    & LoopSpec & 479.3\,(1.28$\times$) & 381.5\,(1.61$\times$) & 442.5\,(1.35$\times$) & 407.8\,(1.48$\times$) & 411.7\,(1.48$\times$) & 435.9\,(1.24$\times$) & 352.4\,(1.50$\times$) & 403.9\,(1.32$\times$) & 374.8\,(1.41$\times$) & 378.1\,(1.41$\times$) \\
    & WaveFront & 437.1\,(1.40$\times$) & 413.5\,(1.49$\times$) & 416.9\,(1.43$\times$) & 421.2\,(1.43$\times$) & 418.9\,(1.45$\times$) & 390.6\,(1.38$\times$) & 379.9\,(1.39$\times$) & 387.7\,(1.38$\times$) & 376.8\,(1.41$\times$) & 382.0\,(1.39$\times$) \\
    & \textbf{\systemname{}} & \textbf{138.0}\,(\textbf{4.43}$\times$) & \textbf{82.6}\,(\textbf{7.44}$\times$) & \textbf{129.7}\,(\textbf{4.60}$\times$) & \textbf{113.5}\,(\textbf{5.31}$\times$) & \textbf{106.2}\,(\textbf{5.72}$\times$) & \textbf{143.9}\,(\textbf{3.75}$\times$) & \textbf{81.5}\,(\textbf{6.50}$\times$) & \textbf{131.8}\,(\textbf{4.05}$\times$) & \textbf{113.4}\,(\textbf{4.67}$\times$) & \textbf{106.8}\,(\textbf{4.98}$\times$) \\
    \midrule
    \multirow{4}{*}{\makecell[l]{Raven-OLMo-1.35B\\($L=32$)}}
    & Vanilla & 692.2 & 691.4 & 688.3 & 688.1 & 689.6 & 616.0 & 605.0 & 582.0 & 611.9 & 601.6 \\
    & LoopSpec & 527.2\,(1.31$\times$) & 465.2\,(1.49$\times$) & 405.7\,(1.70$\times$) & 402.2\,(1.71$\times$) & 434.8\,(1.59$\times$) & 559.5\,(1.10$\times$) & 489.7\,(1.24$\times$) & 429.4\,(1.36$\times$) & 427.0\,(1.43$\times$) & 459.9\,(1.31$\times$) \\
    & WaveFront & 404.5\,(1.71$\times$) & 374.9\,(1.84$\times$) & 359.0\,(1.92$\times$) & 359.4\,(1.91$\times$) & 368.3\,(1.87$\times$) & 394.0\,(1.56$\times$) & 373.9\,(1.62$\times$) & 361.9\,(1.61$\times$) & 356.6\,(1.72$\times$) & 367.0\,(1.64$\times$) \\
    & \textbf{\systemname{}} & \textbf{201.0}\,(\textbf{3.44}$\times$) & \textbf{131.0}\,(\textbf{5.28}$\times$) & \textbf{121.3}\,(\textbf{5.68}$\times$) & \textbf{146.2}\,(\textbf{4.71}$\times$) & \textbf{138.7}\,(\textbf{4.97}$\times$) & \textbf{185.1}\,(\textbf{3.33}$\times$) & \textbf{123.3}\,(\textbf{4.91}$\times$) & \textbf{111.6}\,(\textbf{5.22}$\times$) & \textbf{138.9}\,(\textbf{4.41}$\times$) & \textbf{129.9}\,(\textbf{4.63}$\times$) \\
    \bottomrule
  \end{tabular}}
\end{table*}
\section{Implementation}
\label{sec:implementation}

\subsection{NPU Graphs and KV Management}
\label{sec:impl-graphs}

Following the subgraph-based execution approach used in mobile NPU systems~\cite{xu2025fastnpu,chen2025heteroinfer,yin2026shadownpu}, we divide each model into multiple partitions because a single NPU session cannot accommodate the model under its memory mapping limit. Since NPU graphs have fixed numbers of query rows and KV cache inputs, we compile graph variants for single-row decoding and batching queries from the same or different loops. Each loop maintains a separate KV cache indexed by token position. 
To avoid rounding differences in quantized attention~\cite{yuan2025numerical,koziev2026losslessness} and improve reproducibility across graph variants, we use the same position-dependent attention partitioning for each query, regardless of the graph variant.

\subsection{Host Execution}
\label{sec:impl-host}

A C++ runtime manages NPU execution through the QNN API of the Qualcomm AI Runtime~\cite{qualcomm_qairt}. The host selects the required graph variant and executes each NPU call synchronously. Between calls, it prepares position and attention-mask inputs, updates KV caches, and uses the outputs of the separate LM-head graph for token selection and verification. These host operations lie on the decoding critical path and are included in end-to-end latency measurements.

\section{Evaluation}
\label{sec:evaluation}

We compare \systemname{} with existing self-speculative decoding methods for Looped Transformers and analyze the sources of its speedup. We examine its sensitivity to context length and measure the memory overhead and energy consumption.

\subsection{Evaluation Setup}
\label{sec:eval-setup}

\noindent\textbf{Benchmarks.}
We evaluate \systemname{} on four widely used benchmarks for Looped Transformers~\cite{zhu2025ouro,huang2026looped,yu2026loopcd}, covering mathematical reasoning (GSM8K~\cite{cobbe2021gsm8k} and MATH500~\cite{hendrycks2021math,lightman2024verify}) and code generation (HumanEval+ and MBPP+~\cite{liu2023evalplus,chen2021humaneval,austin2021mbpp}). We follow the standard evaluation setup for each benchmark. 
Since all methods produce identical token sequences, we evaluate decoding latency rather than task accuracy. Given the cost of full-benchmark evaluation on mobile devices, we follow prior work~\cite{wang2026lever,xin2026sereno} by sampling subsets. We randomly sample 150 problems from each benchmark.

\noindent\textbf{Models and platforms.}
We use three Looped Transformer models, Ouro-1.4B~\cite{zhu2025ouro}, Huginn-3.5B~\cite{geiping2025recurrent}, and Raven-OLMo-1.35B~\cite{mcleish2026retrofit}, with loop counts ($L$) of 4, 8, and 32, respectively. All models use W8A16 quantization with a 16-bit KV cache. We run these models on two smartphones with different generations of Qualcomm Hexagon NPUs, the Samsung Galaxy S26 Ultra (Snapdragon 8 Elite Gen 5) and the Xiaomi 15 Ultra (Snapdragon 8 Elite).

\noindent\textbf{Baselines.} We compare \systemname{} with three decoding methods. \emph{Vanilla} performs the standard autoregressive decoding by completing all loops for each token. \emph{LoopSpec}~\cite{cho2026loopspec} and \emph{WaveFront Decoding}~\cite{ha2026wavefront} are recently proposed self-speculative decoding methods for accelerating Looped Transformers. WaveFront Decoding generates a single draft proposal at a fixed loop depth, whereas LoopSpec generates an additional proposal at a deeper loop. We implement both methods on mobile NPUs without changing their algorithms. All methods use the same quantized models, attention kernels, NPU runtime settings, and optimizations. For tunable parameters, we follow the selection rules of the original papers and choose the fastest configurations on each NPU.

\noindent\textbf{Metrics.}
We measure decoding latency in milliseconds per token, computed as the total decoding time divided by the number of tokens generated after the first token. The measured time includes computation and runtime overhead during decoding, including NPU graph execution, LM-head computation, KV cache updates, token verification, and rollback.

\subsection{Overall Performance}
\label{sec:system-perf}

Table~\ref{tab:accuracy} shows that \systemname{} achieves the lowest decoding latency across all models, benchmarks, and mobile platforms. LoopSpec and WaveFront Decoding achieve overall speedups of 1.31--1.87$\times$ over Vanilla, whereas \systemname{} achieves 3.30--5.72$\times$. \systemname{} achieves these speedups while generating exactly the same token sequences as Vanilla.

Huginn-3.5B shows the largest speedup over the baselines. The main reason is that Huginn-3.5B has more parameters than the other two models and incurs higher weight transfer costs during decoding. Since \systemname{} reduces repeated weight transfers during recurrent execution, these higher costs provide greater opportunities for latency reduction (\S\ref{sec:latency-breakdown}). Raven-OLMo-1.35B achieves greater speedups than Ouro-1.4B, as its 32-loop architecture offers more opportunities for \method{2}.

\subsection{Ablation Study}
\label{sec:ablation}

\begin{table}[t]
    \centering
    \caption{Component ablation on 20 sampled problems on the Galaxy S26 Ultra. Decoding latency is reported in ms/token, with speedup over Vanilla in parentheses. M1, M2, and M3 denote \method{1}, \method{2}, and \method{3}, respectively. ``+ M2'' applies M2 without M1.}
    \label{tab:component-ablation}
    \small
    \setlength{\tabcolsep}{4pt}
    \resizebox{\columnwidth}{!}{%
    \begin{tabular}{lrrr}
        \toprule
        Configuration & Ouro-1.4B & Huginn-3.5B & Raven-OLMo-1.35B \\
        \midrule
            Vanilla
                & 277.2 & 619.8 & 694.3 \\
            + M1
                & 113.0 (2.45$\times$)
                & 113.4 (5.46$\times$)
                & 185.6 (3.74$\times$) \\
            + M2
                & 136.5 (2.03$\times$)
                & 382.9 (1.62$\times$)
                & 529.9 (1.31$\times$) \\
            + M1 + M2
                & 76.2 (3.64$\times$)
                & 116.5 (5.32$\times$)
                & 140.1 (4.95$\times$) \\
            Full (M1 + M2 + M3)
                & \textbf{72.2 (3.84$\times$)}
                & \textbf{106.8 (5.80$\times$)}
                & \textbf{126.7 (5.48$\times$)} \\
        \bottomrule
    \end{tabular}%
    }
\end{table}

Table~\ref{tab:component-ablation} shows how the three mechanisms of \systemname{} contribute to reducing decoding latency. \method{1} (M1, \S\ref{sec:batch-drafting}) achieves the largest reduction, with 2.45--5.46$\times$ speedup over Vanilla. By processing draft tokens at multiple token positions in a single NPU call, M1 reduces repeated weight transfers. \method{2} (M2, \S\ref{sec:delayed-verification}) also reduces latency by executing deferred computations at the same loop depth together to reduce KV cache access costs. 
Adding M2 to M1 further reduces latency on Ouro-1.4B and Raven-OLMo-1.35B, while latency remains nearly unchanged on Huginn-3.5B. The two mechanisms could compete for HMX input rows and may incur additional KV cache access costs when executed together. \method{3} (M3, \S\ref{sec:orchestrator}) coordinates their execution based on these costs, increasing the speedup over Vanilla by an additional 0.20--0.53$\times$ across the three models.

\subsection{In-Depth Analysis}
\label{sec:latency-breakdown}

\begin{figure}[t]
    \centering
    \captionsetup[subfigure]{
        font=footnotesize,
        labelfont=normalfont,
        textfont=normalfont,
        justification=centering,
        skip=2pt
    }

    \begin{subfigure}[t]{\columnwidth}
        \centering
        \includegraphics[width=\linewidth]{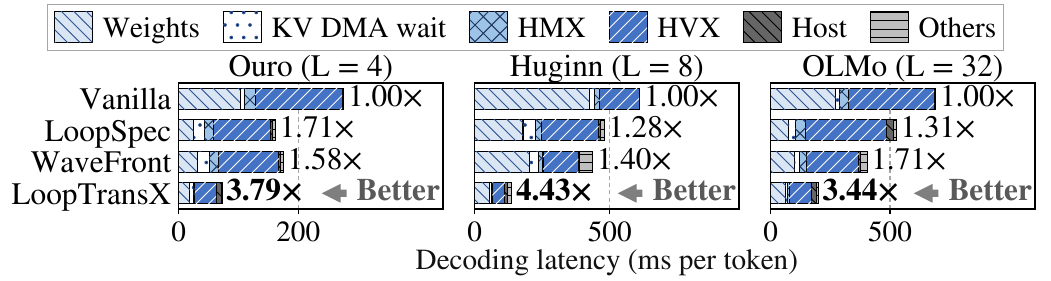}
        \caption{Decoding latency breakdown.}
    \end{subfigure}\par

    \includegraphics[width=0.80\linewidth]{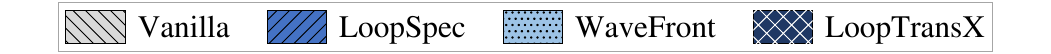}\par

    \begin{subfigure}[t]{0.49\columnwidth}
        \centering
        \includegraphics[width=\linewidth]{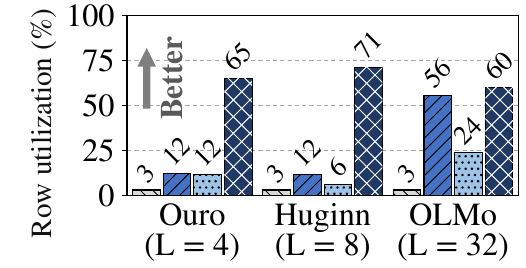}
        \caption{HMX input row utilization.}
    \end{subfigure}\hfill
    \begin{subfigure}[t]{0.49\columnwidth}
        \centering
        \includegraphics[width=\linewidth]{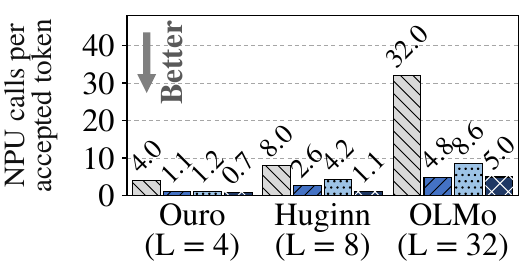}
        \caption{NPU calls per accepted token.}
    \end{subfigure}

    \caption{NPU execution characteristics across the three Looped Transformers. (a) Decoding latency breakdown. 
    (b) Average HMX input row utilization per call. (c) Average NPU calls per accepted token.}
    \label{fig:latency-breakdown}
\end{figure}

\noindent\textbf{Latency breakdown.}
Figure~\ref{fig:latency-breakdown}(a) shows the breakdown of decoding latency across the three models. Compared with Vanilla, \systemname{} achieves 4.3--7.9$\times$ lower weight transfer time by allowing multiple queries to share the model weights loaded in a single NPU call. On Huginn-3.5B, weight transfers alone take 425 ms out of the total 612 ms decoding latency under Vanilla. Since weight transfers dominate the latency, reducing repeated weight transfers has a greater impact on Huginn-3.5B than on the other two models. However, in LoopSpec and WaveFront Decoding, the time saved by sharing weight transfers is partially offset by the cost of loading and preparing separate KV caches for queries from different loops. \systemname{} controls this overhead by prioritizing queries at the same loop depth, allowing them to share KV cache access costs. This lowers KV DMA wait time and results in 3.1--4.1$\times$ lower HVX execution time.

\noindent\textbf{HMX input row utilization.}
Figure~\ref{fig:latency-breakdown}(b) shows that \systemname{} increases average input row utilization from approximately 3\% with Vanilla to 60--71\%, exceeding both LoopSpec and WaveFront Decoding across the three models. \systemname{} does not always fully utilize the HMX input rows because processing queries from different loops together can incur additional KV cache access costs that exceed the benefits. Notably, on Raven-OLMo-1.35B, LoopSpec and \systemname{} achieve similar input row utilization (56\% for LoopSpec and 60\% for \systemname{}), yet \systemname{} achieves a 2.62$\times$ speedup over LoopSpec. While LoopSpec processes queries from different loops together, \systemname{} prioritizes queries at the same loop depth to control KV cache access costs. These results show that efficient NPU execution requires considering not only the number of occupied rows but also the KV cache access costs.

\noindent\textbf{NPU calls per accepted token.}
We measure the number of NPU calls per accepted token. Figure~\ref{fig:latency-breakdown}(c) shows that \systemname{} reduces NPU calls per accepted token by 82.5--86.3\% compared with Vanilla. Compared with LoopSpec, \systemname{} reduces them by 36\% and 58\% on Ouro-1.4B and Huginn-3.5B, respectively. On Raven-OLMo-1.35B, the two methods require nearly the same number of NPU calls per accepted token. This is because its larger loop count allows LoopSpec to process more tokens under verification in parallel, already utilizing 56\% of the HMX input rows and leaving fewer opportunities for further parallelization. 

\begin{figure}[t]
    \centering
    \captionsetup[subfigure]{
        font=footnotesize,
        labelfont=normalfont,
        textfont=normalfont,
        justification=centering,
        singlelinecheck=false,
        margin=0pt,
        skip=2pt
    }

    \begin{subfigure}[t]{0.43\columnwidth}
        \centering
        \includegraphics[width=\linewidth]{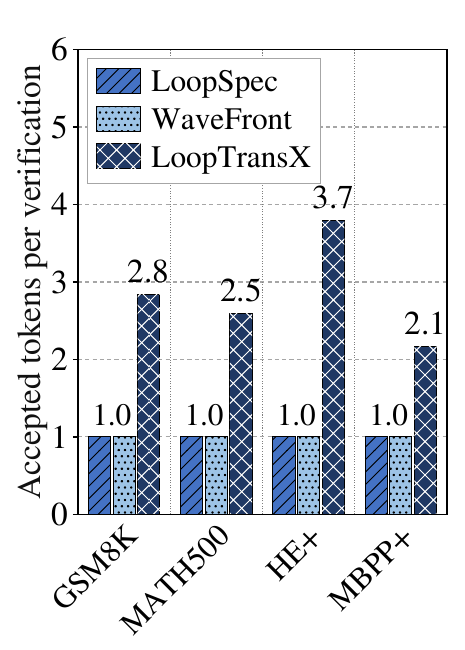}
        \caption{Accepted tokens per verification.}
    \end{subfigure}\hfill%
    \begin{subfigure}[t]{0.55\columnwidth}
        \centering
        \includegraphics[width=\linewidth]{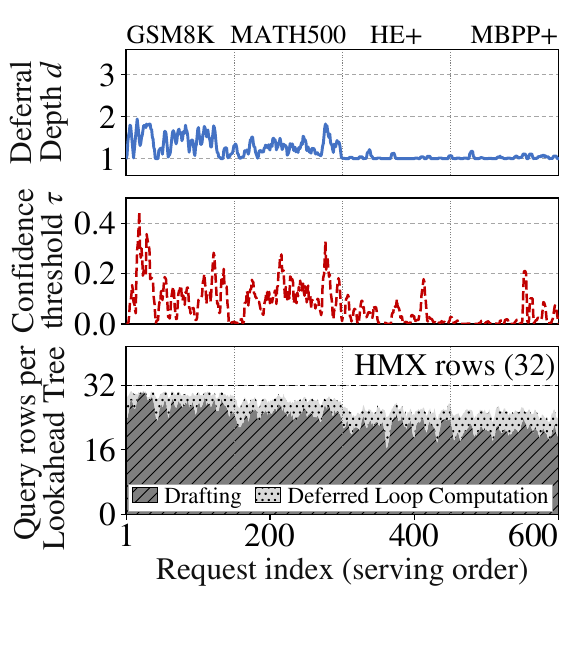}
        \caption{Runtime adaptation.}
    \end{subfigure}

    \caption{Accepted length and runtime adaptation of Ouro-1.4B on the Galaxy S26 Ultra. (a) Average number of accepted tokens per verification across four benchmarks. (b) Changes in the deferral depth ($d$), confidence threshold ($\tau$), and HMX input row allocation between drafting and deferred loop computation.}
    \label{fig:adapt-tb}
\end{figure}

\noindent\textbf{Accepted length.}
Figure~\ref{fig:adapt-tb}(a) compares the average accepted length of Ouro-1.4B on the Galaxy S26 Ultra. Accepted length counts tokens accepted per final-loop verification. While LoopSpec and WaveFront Decoding advance one token at a time, \systemname{} accepts an average of 2.1--3.7 tokens per verification across the four benchmarks. By advancing decoding before all loops are complete and executing deferred loop computations together, \systemname{} lets multiple tokens within a Lookahead Tree share recurrent NPU execution costs.

\noindent\textbf{Runtime adaptation.}
Figure~\ref{fig:adapt-tb}(b) shows how \method{3} (\S\ref{sec:orchestrator}) adjusts the deferral depth ($d$), confidence threshold ($\tau$), and HMX input row allocation across benchmarks. For GSM8K, MATH500, and MBPP+, \method{3} varies $d$ and $\tau$ across requests to balance additional NPU time against expected rollback costs. For HumanEval+, \method{3} typically selects loop 1 as the deferral depth with a near-zero confidence threshold because the expected savings from avoiding rollbacks are smaller than the additional NPU time required before advancing decoding. With more loop computations deferred by loop deferral, \method{3} allocates a larger fraction of HMX input rows to deferred loop computation on HumanEval+. These results show that \method{3} adapts both loop deferral decisions and HMX input row allocation to the decoding characteristics of each workload.

\begin{table}[t]
    \centering
    \caption{Decoding latency (ms/token) of Ouro-1.4B on the Galaxy S26 Ultra across different context lengths. Speedups are measured relative to Vanilla.
    }
    \label{tab:ctx-length}
    \small
    \setlength{\tabcolsep}{3pt}
    \resizebox{\columnwidth}{!}{%
    \begin{tabular}{lrrrr}
        \toprule
        Context & Vanilla & LoopSpec & WaveFront & \systemname{} \\
        \midrule
        1K & 230.2
           & 113.6 (2.03$\times$)
           & 117.0 (1.97$\times$)
           & \textbf{57.0 (4.04$\times$)} \\
        2K & 268.8
           & 157.7 (1.70$\times$)
           & 164.4 (1.64$\times$)
           & \textbf{73.8 (3.64$\times$)} \\
        3K & 320.4
           & 215.4 (1.49$\times$)
           & 222.7 (1.44$\times$)
           & \textbf{95.2 (3.37$\times$)} \\
        \bottomrule
    \end{tabular}%
    }
\end{table}

\noindent\textbf{Impact of context length.}
Table~\ref{tab:ctx-length} compares the decoding latency of \systemname{} and the baselines at context lengths from 1K to 3K tokens. Although the speedup over Vanilla decreases for all three methods, \systemname{} achieves a 3.37$\times$ speedup at 3K tokens, while both baselines fall below 1.5$\times$. Longer contexts require more KV entries to be loaded and prepared. This reduces the relative benefit of reducing repeated weight transfers. However, \systemname{} prioritizes queries at the same loop depth, allowing them to share the cost of loading and preparing KV caches. This helps \systemname{} maintain higher speedups as the context length increases. We evaluate context lengths up to 3K tokens because the 4K configuration exceeds the available device memory.

\subsection{Memory Overhead}
\label{sec:system-overhead}

\begin{figure}[t]
    \centering
    \captionsetup[subfigure]{
        font=footnotesize,
        labelfont=normalfont,
        textfont=normalfont,
        justification=centering,
        skip=2pt
    }

    \begin{subfigure}[t]{0.49\columnwidth}
        \centering
        \begin{minipage}[t][0.85\linewidth][t]{\linewidth}
            \centering
            \includegraphics[width=\linewidth,height=0.85\linewidth,keepaspectratio]{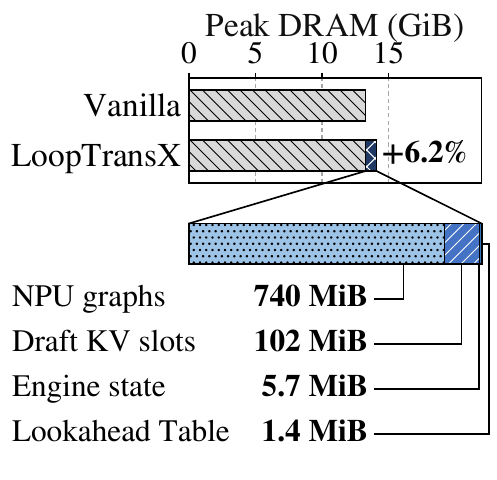}
        \end{minipage}
        \caption{Peak DRAM usage.}
    \end{subfigure}\hfill
    \begin{subfigure}[t]{0.49\columnwidth}
        \centering
        \begin{minipage}[t][0.85\linewidth][t]{\linewidth}
            \centering
            \includegraphics[width=\linewidth,height=0.85\linewidth,keepaspectratio]{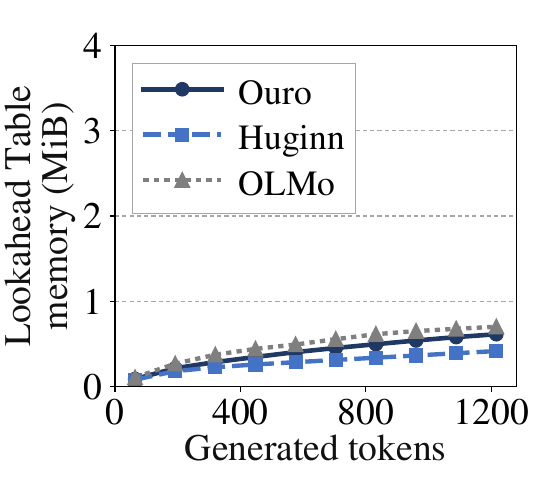}
        \end{minipage}
        \caption{Lookahead Table memory.}
    \end{subfigure}

    \caption{Average memory overhead of \systemname{} on the Galaxy S26 Ultra. (a) Peak DRAM usage of Vanilla and \systemname{}, with a breakdown of the additional memory. (b) Memory usage of the Lookahead Table as the number of generated tokens increases.}
    \label{fig:system-overhead}
\end{figure}

Figure~\ref{fig:system-overhead}(a) compares the peak DRAM usage of Vanilla and \systemname{}. \systemname{} increases peak DRAM usage by 6.2\% (850 MiB). The largest overhead comes from additional NPU graphs (740 MiB) required to support the execution shapes. Draft KV slots use 102 MiB to temporarily store KV entries for draft tokens. The engine state requires only 5.7 MiB to maintain scheduling information and execution statistics, while the Lookahead Table~(\S\ref{sec:batch-drafting}) uses 1.4 MiB to store past contexts and predictions. Figure~\ref{fig:system-overhead}(b) shows how Lookahead Table memory usage grows with the number of generated tokens. Across three models, its memory usage remains within 1.4 MiB even after generating 1,200 tokens.

\subsection{Power and Energy Consumption}
\label{sec:power-energy}

\begin{figure}[t]
    \centering
    \captionsetup[subfigure]{
        font=footnotesize,
        labelfont=normalfont,
        textfont=normalfont,
        justification=centering,
        skip=2pt
    }

    \begin{subfigure}[t]{0.49\columnwidth}
        \centering
        \includegraphics[width=\linewidth]{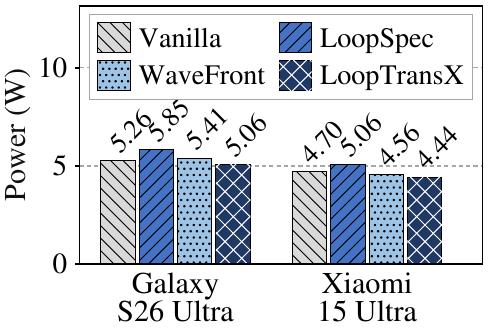}
        \caption{Average power consumption.}
    \end{subfigure}\hfill
    \begin{subfigure}[t]{0.49\columnwidth}
        \centering
        \includegraphics[width=\linewidth]{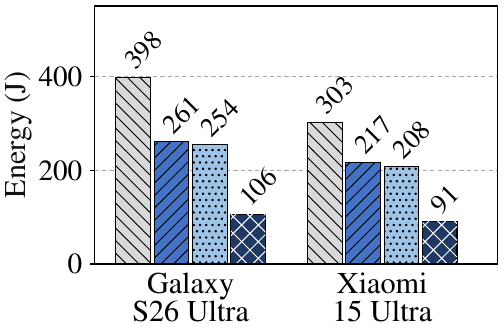}
        \caption{Total decoding energy consumption.}
    \end{subfigure}
    \caption{Power and energy consumption during decoding with Ouro-1.4B.
    (a) Average power consumption (W). (b) End-to-end decoding energy consumption (J).}
    \label{fig:power-energy}
\end{figure}

We compare the average power and total energy consumption of \systemname{} and the baselines during decoding. Figure~\ref{fig:power-energy}(a) shows that \systemname{} maintains similar average power to the baselines despite its higher HMX input row utilization. 
HMX processes multiple input rows in parallel with little additional execution cost. Queries within the same NPU call share weight transfers, and those at the same loop depth also share KV cache loading and preparation. Therefore, higher HMX input row utilization does not require a proportional increase in memory traffic. To enable such sharing, \systemname{} schedules queries between NPU calls, reducing overall decoding time without increasing the average power consumption. 


As shown in Figure~\ref{fig:power-energy}(b), \systemname{} reduces decoding energy consumption from 398 J to 106 J on the Galaxy and from 303 J to 91 J on the Xiaomi compared with Vanilla. By reducing the number of NPU calls and sharing weight transfers and KV cache accesses, \systemname{} reduces decoding time. Combined with similar average power (Figure~\ref{fig:power-energy}(a)), the shorter decoding time accounts for the energy savings.


\section{Related Work}
\label{sec:related-work}

\noindent\textbf{Looped Transformers.}
Prior studies have explored how recurrent computation improves parameter efficiency and reasoning capabilities~\cite{zhu2025ouro,geiping2025recurrent,mcleish2026retrofit}. LoopCD~\cite{yu2026loopcd} improves reasoning accuracy by reducing the influence of overconfident early-loop predictions on final token selection. Mixture-of-Recursions~\cite{bae2025mixture} and Think-at-Hard~\cite{fu2026think} dynamically adjust the number of loops executed for each token. These studies focus on improving how Looped Transformers use recurrent computation to generate accurate predictions.

Another line of work focuses on accelerating Looped Transformers. MELT~\cite{vendrell2026melt} enables KV cache sharing across loops through additional training, while LoopAhead~\cite{liu2026loopahead} uses a trained draft model. Geiping et al.~\cite{geiping2026parallel} use diffusion-based parallel sampling. These approaches require additional training or can change the decoding output. LoopSpec~\cite{cho2026loopspec} and WaveFront Decoding~\cite{ha2026wavefront} accelerate decoding through lossless self-speculative decoding. Our work focuses on training-free, lossless decoding acceleration on mobile NPUs.

\noindent\textbf{LLM acceleration on mobile NPUs.} 
Mobile NPUs have been explored for running LLMs on device. llm.npu~\cite{xu2025fastnpu} offloads prompt processing to the NPU by splitting the prompt into fixed-size chunks. ShadowNPU~\cite{yin2026shadownpu} reduces the attention computation left on the CPU or GPU by computing attention only for the important tokens, which the NPU estimates. HeteroInfer~\cite{chen2025heteroinfer} combines the NPU with the GPU during prefill and decoding. Other systems exploit the NPU capacity unused during decoding. Hao et al.~\cite{hao2026mobiletesttime} observe that HMX is underutilized because each decoding step processes only one token, and they use the spare capacity to run test-time scaling in parallel, improving the accuracy of smaller models. NPUGen~\cite{wang2026npugen} observes that the NPU stays idle while the CPU or GPU decodes, and uses it to recompute evicted KV entries for long contexts instead of reading them from storage. 
Unlike these studies, we focus on leveraging the recurrent structure of Looped Transformers to accelerate decoding on mobile NPUs.
\section{Discussion}
\label{sec:discussion}
\noindent\textbf{Compatibility with other inference optimizations.}
\systemname{} reduces decoding latency by increasing batching opportunities while controlling cross-loop KV cache access costs. The latency of individual NPU calls can be further reduced through existing inference optimizations. For example, quantization reduces the amount of data transferred for model weights, while optimized attention kernels reduce the cost of attention computation. These optimizations can be integrated with \systemname{} to reduce both the number of NPU calls and the execution cost of each call.

\noindent\textbf{Applicability and limitations.}
Although \systemname{} reduces decoding latency across all evaluated workloads, its speedup may vary with workload and model characteristics. When token sequences rarely repeat, \method{1} may retrieve fewer draft tokens from the Lookahead Table. Similarly, when intermediate-loop predictions do not reach the confidence threshold until later loops, \method{2} has fewer opportunities to defer and batch loop computations. 
Such dependence on the availability and quality of draft tokens is common to self-speculative decoding methods.

\systemname{} requires additional DRAM to maintain the Lookahead Table, engine state, and other runtime resources. In our evaluation, peak DRAM usage increases by 6.2\% compared with Vanilla. This additional memory requirement may limit the applicability of \systemname{} on devices with tight memory budgets. We evaluate \systemname{} only on Qualcomm Hexagon NPUs. Other mobile NPUs, such as the Samsung Exynos NPU, also employ dedicated tensor and vector engines~\cite{park2025exynos}. We expect \systemname{} to benefit from NPUs with matrix units similar to HMX that can process multiple input rows with little additional execution cost.

\section{Conclusion}
\label{sec:conclusion}

We presented \systemname{}, a system for lossless acceleration of Looped Transformer decoding on mobile NPUs. \systemname{} drafts multiple tokens using previously observed token sequences and intermediate-loop predictions. It defers the remaining computations for parallel execution at the same loop depth. A runtime scheduler balances the allocation of HMX input rows between the two methods. Through these mechanisms, \systemname{} substantially reduces decoding latency without changing the decoding output, enabling Looped Transformers to run efficiently on mobile devices.

\bibliographystyle{ACM-Reference-Format}
\bibliography{references}

\end{document}